\documentclass{midl} 

\usepackage{mwe} 
\jmlrvolume{-- Under Review}
\jmlryear{2027}
\jmlrworkshop{Full Paper -- MIDL 2027 submission}
\editors{Under Review for MIDL 2027}

\title[Investigating Self-Supervised Representation Transfer for Fazekas Prediction]{From Pretext Tasks to Clinical Scores: Investigating Self-Supervised Representation Transfer for Fazekas Score Prediction}

\midlauthor{\Name{Tasneem Nasser\nametag{$^{1,2}$}} \Email{tasneem.nasser@ucalgary.ca}\\
\Name{Roberto Souza\nametag{$^{2,3}$}} \Email{roberto.souza2@ucalgary.ca}\\
\Name{Naser El-Sheimy\nametag{$^{4}$}} \Email{elsheimy@ucalgary.ca}\\
\addr $^{1}$ Department of Biomedical Engineering, University of Calgary\\
\addr $^{2}$ Hotchkiss Brain Institute, University of Calgary\\
\addr $^{3}$ Department of Electrical and Software Engineering, University of Calgary\\
\addr $^{4}$  Department of Geomatics Engineering, University of Calgary}

\usepackage{graphicx}
\usepackage{booktabs}
\begin{document}

\maketitle
\begin{abstract}
Self-supervised learning (SSL) reduces reliance on labeled medical imaging data. We investigate domain-specific and general-purpose SSL pretraining for periventricular white matter hyperintensity Fazekas score prediction. Using SwinUNETR adapted to image-level prediction through multi-scale encoder feature aggregation, we compare voxel-level brain age prediction, image inpainting, and their multitask combination against training from scratch under an identical downstream architecture and fine-tuning protocol. Across nine training-set sizes ranging from 15 to 182 subjects, with five independent runs per configuration, multitask pretraining consistently outperforms training from scratch in balanced accuracy, macro-F1, and quadratic weighted kappa, achieving average absolute improvements of 8.30 percentage points, 10.54 percentage points, and 0.182, respectively. It also outperforms single-task image inpainting in balanced accuracy and macro-F1 across seven of the nine training-set sizes and single-task voxel-level brain age prediction across all nine training-set sizes in all three metrics. These findings highlight the benefits of combining domain-specific and general-purpose pretext tasks for downstream prediction, particularly when labeled data are limited. Our code is available on \href{https://github.com/TasneemN/Investigating-Self-Supervised-Representation-Transfer-for-Fazekas-Score-Prediction}{GitHub}.
\end{abstract}
\section{Introduction}

The effectiveness of supervised deep learning in medical image analysis largely depends on the availability of annotated datasets, which require considerable time and clinical expertise to obtain. Self-supervised learning (SSL) addresses this limitation by learning transferable representations from unlabeled data through pretext tasks \cite{he_foundation_2025,he_global-local_2021}. Common pretext tasks, such as image reconstruction, rotation prediction, and masked image modeling, are generally not tailored to the biological or anatomical characteristics of the structures under investigation \cite{tang_self-supervised_2022,zheng_self-supervised_2024,pathak_context_2016}. Incorporating domain knowledge into pretraining may facilitate the learning of representations relevant to downstream neuroimaging applications \cite{cho_domain_2025}. In our previous work, we introduced voxel-level brain age prediction as a domain-specific pretext task using chronological age as a readily available supervisory signal \cite{nasser_investigating_2026}. We subsequently combined this objective with image inpainting \cite{dominic_improving_2023,pathak_context_2016}, which encourages the learning of complementary spatial and contextual information, demonstrating the benefits of multitask pretraining across several brain magnetic resonance (MR) image segmentation tasks \cite{nasser_combining_2026}.

Despite these findings, whether representations learned through voxel-level brain age prediction, either individually or in combination with image inpainting, can effectively transfer beyond segmentation to image-level prediction remains insufficiently explored. While segmentation relies on spatially localized features, prediction requires the integration of discriminative information across the image volume. This introduces an additional challenge when adapting U-shaped networks, originally employed for these pretext tasks, to prediction. Progressive spatial dimensionality reduction across encoder stages may compromise the preservation of discriminative anatomical information in deeper feature representations. Although multi-scale feature aggregation may address this limitation, it remains unclear which encoder stages provide the most relevant information for downstream prediction. Saliency analysis offers a means of investigating the spatial contributions of different encoder stages and guiding feature selection \cite{Selvaraju_2017_ICCV, bousselham_legrad_2025}.

A clinically relevant application for investigating these challenges is the assessment of white matter hyperintensities (WMHs), commonly observed on T2-weighted fluid-attenuated inversion recovery (FLAIR) MR images and associated with brain aging and cerebral small vessel disease. WMH severity is commonly assessed using the Fazekas scale, a semi-quantitative visual grading system that separately evaluates periventricular and deep WMHs \cite{fazekas_mr_1987,schmid_quantifying_2025}. The contributions of this study are twofold. First, we extend our previous investigation of domain-specific, general-purpose, and multitask SSL pretraining beyond segmentation to periventricular WMH (PVWMH) Fazekas score prediction. Second, we investigate the architectural adaptation of SwinUNETR using saliency-guided encoder feature selection and multi-scale feature aggregation, examining the impact of including or excluding the deepest encoder stage.

\begin{figure}[!htbp]
    \centering

    \makebox[\textwidth][c]{%
        \includegraphics[width=1.0\textwidth]{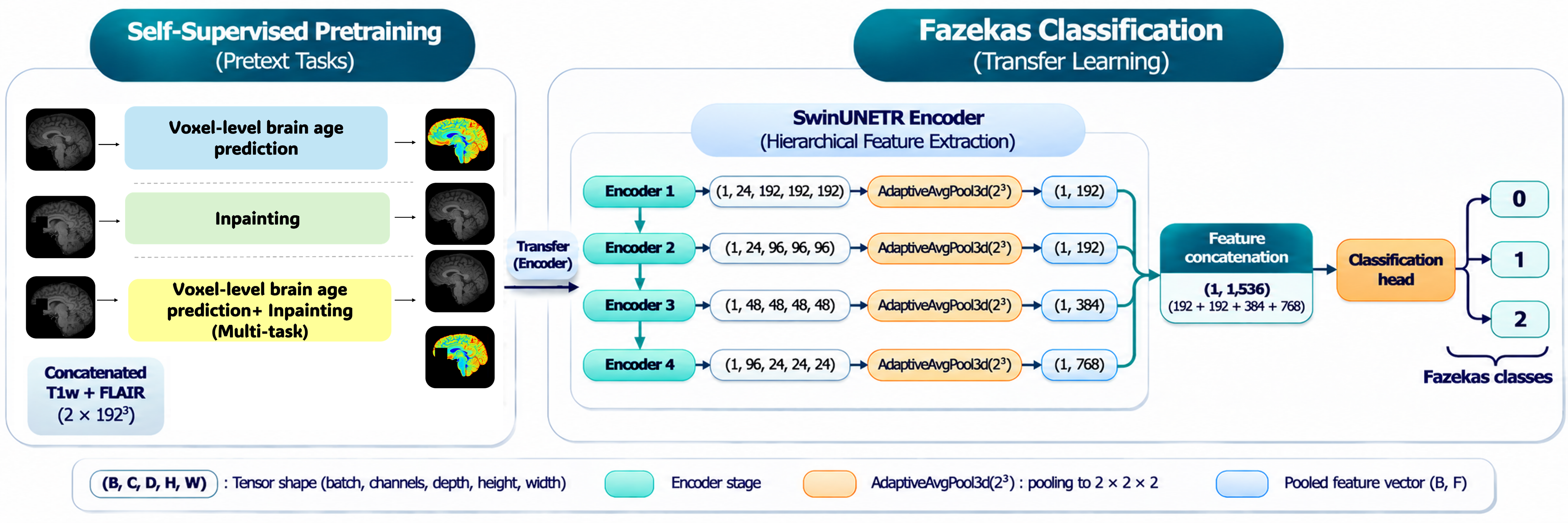}
    }

    \par\smallskip
    \textbf{(a)} Self-supervised pretraining and downstream
    Fazekas score prediction framework.

    \vspace{0.3cm}

    \makebox[\textwidth][c]{%
        \includegraphics[width=1.0\textwidth]{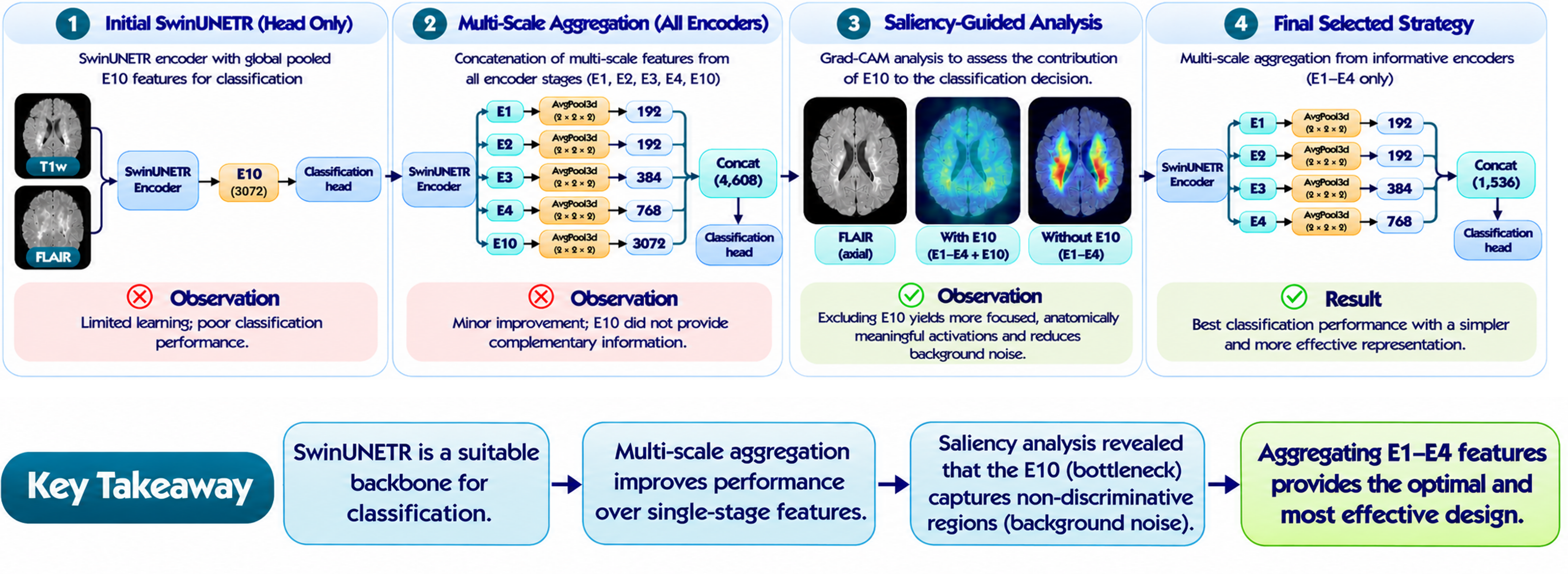}
    }

    \par\smallskip
    \textbf{(b)} Architectural exploration and saliency-guided
    feature aggregation.

    \caption{Overview of the proposed framework and architectural design process.}
    \label{fig:overview}
\end{figure}

\section{Method}
An overview of the proposed framework is presented in Fig.~\ref{fig:overview}. Three self-supervised pretraining strategies are investigated, and the learned representations are subsequently transferred to the downstream periventricular Fazekas score prediction task. To adapt SwinUNETR, originally designed for segmentation, to image-level prediction, multi-scale features extracted from selected encoder stages are aggregated and fed into a prediction head to predict three Fazekas grades (0, 1, and 2). Grade 3, representing severe PVWMH, was absent from the available normative cohort, potentially reflecting the healthy nature of the study population.

\subsection{Datasets}
\begin{figure}[htbp]
    \centering
    \includegraphics[width=\textwidth]{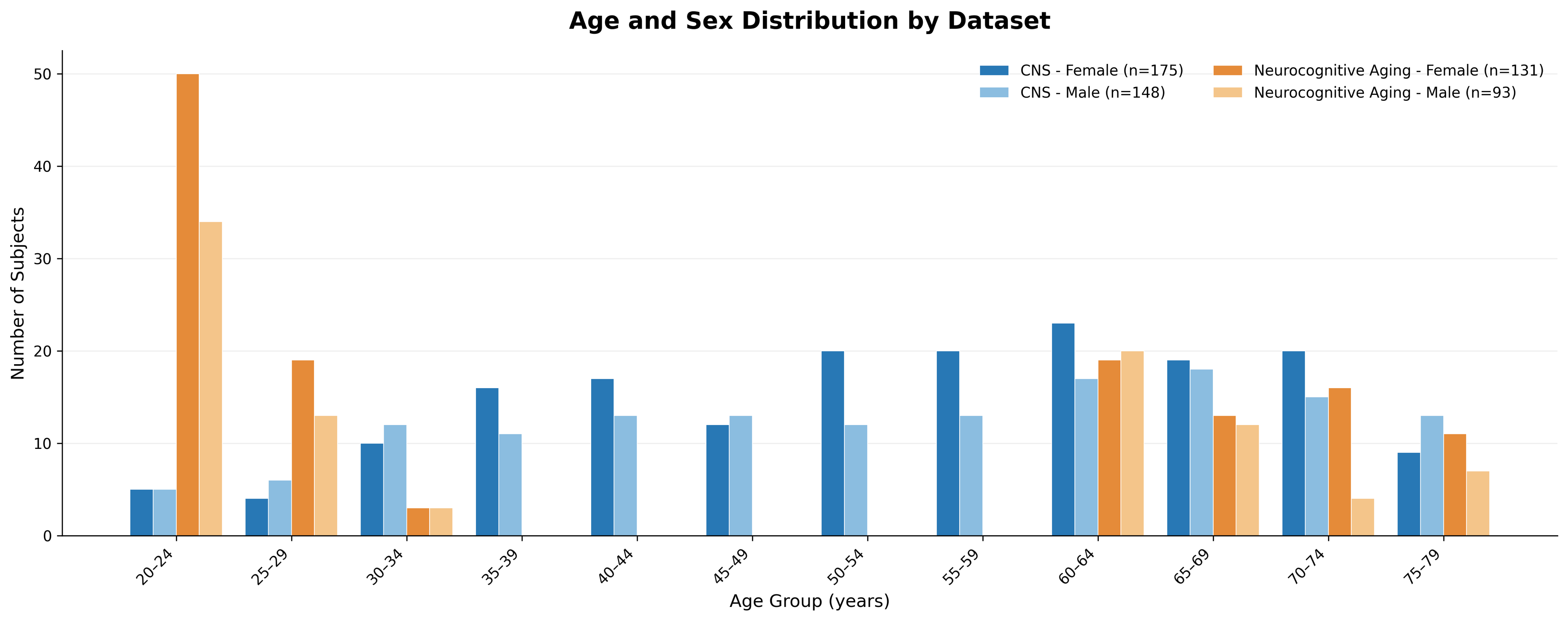}
    \caption{Age and sex distributions of the self-supervised pretraining cohorts from the Calgary Normative Study (CNS) and Neurocognitive Aging datasets.}
    \label{fig:pretraining_distribution}
\end{figure}
\begin{table}[!t]
    \centering
    \caption{Distribution of MR scans and unique subjects across the
             pretraining splits, by cohort. Splits were made at the subject
             level, so no subject appears in more than one split.}
    \label{tab:pretraining_split}
    \begin{tabular}{@{}l rrrr r@{}}
        \toprule
        & \multicolumn{4}{c}{MR scans} & \\
        \cmidrule(lr){2-5}
        Split & CNS & Neurocognitive & Total & \% & Subjects \\
        \midrule
        Training   & 229 & 157 & 386 & 70.6 & 281 \\
        Validation &  62 &  45 & 107 & 19.6 &  81 \\
        Testing    &  32 &  22 &  54 &  9.9 &  41 \\
        \midrule
        Total      & 323 & 224 & 547 & 100.0 & 403 \\
        \bottomrule
    \end{tabular}
\end{table}
For both the Pretext tasks training and downstream Fazekas score prediction, each FLAIR image was rigidly registered to its corresponding T1w image using FreeSurfer's \texttt{mri\_robust \_register} to ensure spatial alignment between the two modalities \cite{reuter_highly_2010}.

\paragraph{Datasets for Pretext Tasks Training.}
Two neuroimaging datasets were used for self-supervised pretraining: the Neurocognitive Aging dataset \cite{spreng_neurocognitive_2022} and the Calgary Normative Study (CNS) \cite{mccreary_calgary_2020}. Only scans with paired T1-weighted (T1w) and T2-weighted fluid-attenuated inversion recovery (FLAIR) MR images were included. The two datasets provide complementary age distributions across adulthood, as illustrated in Fig.~\ref{fig:pretraining_distribution}.

Given the longitudinal nature of the CNS dataset, multiple scans may correspond to the same subject. Therefore, the pretraining dataset was split at the subject level into training, validation, and test sets using an approximately 70:20:10 ratio, with stratification by age and sex. All longitudinal scans from the same subject were assigned to the same subset to prevent data leakage. The distribution of scans and unique subjects across the resulting subsets is summarized in Table~\ref{tab:pretraining_split}.

\paragraph{Dataset for Downstream Fazekas score prediction.}
\begin{table}[!t]
    \centering
    \caption{Class distribution across the nine training-set sizes used for downstream Fazekas score prediction.}
    \label{tab:training_distribution}
    \renewcommand{\arraystretch}{1.2}
    \begin{tabular}{lccccccccc}
        \toprule
        \textbf{Training size} & \textbf{15} & \textbf{30} & \textbf{45} & \textbf{57} & \textbf{75} & \textbf{100} & \textbf{125} & \textbf{150} & \textbf{182} \\
        \midrule
        Class 0 & 5 & 10 & 15 & 19 & 27 & 38 & 48 & 59 & 73 \\
        Class 1 & 5 & 10 & 15 & 19 & 29 & 43 & 58 & 72 & 90 \\
        Class 2 & 5 & 10 & 15 & 19 & 19 & 19 & 19 & 19 & 19 \\
        \bottomrule
    \end{tabular}
\end{table}
The downstream dataset comprised 237 subjects from the CNS with paired T1w and FLAIR images and corresponding PVWMH Fazekas scores. The dataset exhibited an imbalanced class distribution, comprising 93 subjects (39.2\%) with a score of 0, 110 subjects (46.4\%) with a score of 1, and 34 subjects (14.3\%) with a score of 2. To prevent data leakage, the pretraining and downstream cohorts were mutually exclusive at the subject level.

The downstream dataset was partitioned into a training pool of 182 subjects, a class-balanced validation set of 30 subjects (10 per class), and a test set of 25 subjects (10, 10, and 5 from Classes 0, 1, and 2, respectively). To investigate the label efficiency of the different self-supervised pretraining strategies, nine training-set sizes ranging from 15 to 182 subjects were considered. Class-balanced sampling was adopted up to the maximum achievable balanced subset of 57 subjects, followed by proportional expansion of the majority classes while retaining all available Class 2 subjects. The corresponding class distributions and sampling strategies are summarized in Table~\ref{tab:training_distribution}. The validation and test sets remained fixed across all experiments. 
\subsection{Self-Supervised Pretraining Strategies}

Building on our previous investigations of self-supervised pretext tasks for brain MR image segmentation \cite{nasser_combining_2026,nasser_investigating_2026}, we selected SwinUNETR as the backbone architecture based on its superior performance compared to U-Net and UNETR in voxel-level brain age prediction. In this study, we evaluate the transferability of three pretraining strategies to Fazekas score prediction: image inpainting as a general-purpose pretext task, voxel-level brain age prediction as a domain-specific pretext task, and their multitask combination, as illustrated in Fig.~\ref{fig:overview}.
\subsubsection{Image Inpainting}

It is a well-established pretext task in the computer vision domain and was therefore selected as a general-purpose pretext task that does not explicitly incorporate neuroimaging specific prior knowledge \cite{elharrouss_image_2020}. Randomly positioned cubic regions of the input volumes are masked using coarse dropout, and the network is trained to reconstruct the original, uncorrupted T1w and FLAIR images. This reconstruction objective encourages the learning of spatial dependencies, anatomical continuity, and contextual relationships between brain structures. A perceptual reconstruction loss based on AlexNet feature representations is employed to promote structural fidelity beyond voxel-wise intensity agreement \cite{zhang_unreasonable_2018}.

\subsubsection{Voxel-level brain age prediction}
Unlike conventional global brain age estimation, which generates a single age prediction per subject \cite{he_deep_2022,puglisi_synthba_2024}, voxel-level brain age prediction formulates age estimation as a dense regression problem \cite{popescu_local_2021, bintsi_voxel-level_2021, gianchandani_reframing_2023, gianchandani_multitask_2024, nasser_investigating_2026, nasser_combining_2026}. Supervision is derived from chronological age metadata by assigning the subject's age to each voxel within the brain mask. Prior to pretraining, random voxel-wise noise from $[-2,2]$ years were independently added to each voxel in the training age maps to encourage the network to learn voxel-specific representations rather than predict a uniform age value across the entire brain. The resulting age maps were kept fixed and shared between voxel-level brain age prediction and multitask pretraining to ensure consistent supervision across both strategies. No noise was introduced into the validation or test age maps, ensuring that evaluation was performed against the original chronological age values.

The network is optimized using a masked mean absolute error (MAE) loss:

\begin{equation}
    \mathcal{L}_{\mathrm{age}} = \frac{\sum_{v\in\Omega}M_v\left|\hat{A}_v-A_v\right|}{\sum_{v\in\Omega}M_v},
    \label{eq:age_loss}
\end{equation}

\noindent  where $\Omega$ denotes the image domain, $M_v$ is the binary brain mask, and $A_v$ and $\hat{A}_v$ represent the target and predicted age values at voxel $v$, respectively. The loss is computed independently for each volume and subsequently averaged across the valid volumes within the batch. This objective is intended to encourage the extraction of spatially distributed features associated with brain aging. Such representations may be particularly relevant to PVWMH severity assessment, given its association with age-related brain alterations.

\subsubsection{Multitask pretraining}

In this strategy, the two complementary learning objectives, image inpainting and voxel-level brain age prediction, are integrated within a single SwinUNETR architecture \cite{nasser_combining_2026}. Both tasks utilize a common encoder and decoder, followed by separate prediction heads. The network receives corrupted MR volumes, from which the reconstruction head recovers the original images, while the age prediction head estimates voxel-wise age values within the non-masked brain regions.
The overall optimization objective is formulated as:

\begin{equation}
    \mathcal{L}_{\mathrm{MT}} =
    \lambda_{\mathrm{rec}}\mathcal{L}_{\mathrm{rec}} +
    \lambda_{\mathrm{age}}\mathcal{L}_{\mathrm{age}},
    \label{eq:multitask_loss}
\end{equation}

\noindent where $\mathcal{L}_{\mathrm{rec}}$ and $\mathcal{L}_{\mathrm{age}}$ denote the perceptual reconstruction and masked age regression losses, respectively, and $\lambda_{\mathrm{rec}}=100$ and $\lambda_{\mathrm{age}}=1$ are the weighting coefficients controlling their relative contributions to the overall loss.

The joint optimization of the two pretext tasks aims to learn complementary feature representations that are more generalizable and transferable to downstream tasks. Following pretraining, the learned encoder weights are transferred to the downstream Fazekas score prediction architecture, enabling a controlled comparison of the three pretraining strategies under identical downstream training conditions.

\paragraph{Self-Supervised Pretraining Configuration.}
For training and validation, all image volumes were padded to a minimum spatial size of $256 \times 256 \times 256$ voxels. Randomly cropped patches of size $192 \times 192 \times 192$ voxels were used during training to retain most of the brain volume while introducing spatial variability. During testing, inference was performed over the original image volumes using MONAI's sliding window inference function with a patch size of $192 \times 192 \times 192$ voxels, enabling full-volume prediction \cite{monai_sliding_window}.

All three pretext tasks were trained for a maximum of 1,000 epochs using an initial learning rate of $10^{-3}$ and a weight decay of $10^{-4}$. A step-based learning rate scheduler was adopted for each pretraining strategy, with the learning rate reduced by a factor of 0.8 every 70 epochs for image inpainting, 0.6 every 150 epochs for voxel-level brain age prediction, and 0.8 every 150 epochs for multitask pretraining.

\subsection{Downstream Task: Fazekas Score Prediction}
\subsubsection{Architectural Adaptation and Fine-tuning}

To adapt SwinUNETR, originally designed for segmentation, to image-level Fazekas score prediction, we investigated different configurations for encoder feature selection and aggregation, as illustrated in Fig.~\ref{fig:overview}(b). The initial configuration utilized only the bottleneck features for prediction. However, its limited prediction performance motivated the exploration of multi-scale feature aggregation to incorporate complementary information from different encoder stages. We initially aggregated features from five encoder stages (Encoders 1--4 and Encoder 10). Qualitative Grad-CAM \cite{Selvaraju_2017_ICCV, bousselham_legrad_2025} analysis revealed more spatially diffuse activations extending into background regions when Encoder 10 was included. Based on this observation, we investigated an alternative configuration that excluded the deepest encoder stage. Aggregating features from Encoders 1--4 yielded the best prediction performance among the investigated configurations and was therefore selected for the subsequent representation transfer experiments.

In the final architecture, the feature maps extracted from the four selected encoder stages are independently processed using adaptive average pooling to a spatial resolution of $2 \times 2 \times 2$, retaining coarse spatial information while reducing feature dimensionality. The pooled feature maps are then flattened into feature vectors of dimensions 192, 192, 384, and 768, respectively. These vectors are concatenated to form a 1,536-dimensional feature representation, which is subsequently fed into a prediction head to predict the three PVWMH Fazekas grades.

\subsubsection{Experimental Setup}
For downstream Fazekas score prediction, a custom cropping function was developed to extract volumes of size $192 \times 192 \times 192$ voxels based on the spatial extent of the binary brain mask, maximizing the preservation of brain tissue while removing unnecessary background regions. Although the downstream task focuses on PVWMH severity, information from other brain regions, including deep white matter regions, may provide complementary information relevant to prediction. Therefore, rather than restricting the input to the periventricular region, the cropping strategy was designed to preserve as much of the brain volume as possible, allowing the network to explore potential relationships between PVWMH and other brain characteristics. 

Several learning rates were empirically investigated, and an initial learning rate of $10^{-4}$ was selected based on validation performance, as higher learning rates occasionally prevented convergence. Early stopping was also explored; however, identifying a consistent patience criterion was challenging due to variability in convergence behavior, with some models exhibiting improvements only after 100 epochs. Therefore, all downstream models were trained for 300 epochs using the Adam optimizer with a weight decay of $10^{-4}$. A step-based learning rate scheduler was employed, reducing the learning rate by a factor of 0.6 every 60 epochs. A batch size of 2 was used with gradient accumulation to achieve an effective batch size of 8. A dropout rate of 0.6 was applied within the prediction head to mitigate overfitting. For each of the nine training-set sizes, four initialization strategies were evaluated: training from scratch, initialization with image inpainting pretrained weights, initialization with voxel-level brain age prediction pretrained weights, and initialization with multitask pretrained weights. In all cases, the entire downstream network, including the encoder and prediction head, was optimized using the same architecture and training configuration. Each experiment was repeated five times to account for variability across runs and enable a systematic comparison of the transferability and label efficiency of the three pretraining strategies relative to training from scratch.
\begin{table}[!t]
    \centering
    \caption{Downstream Fazekas score prediction performance across nine training-set sizes and four initialization strategies. Results are reported as mean $\pm$ standard deviation over 5 independent runs. CE denotes cross-entropy loss, BA balanced accuracy, QWK quadratic weighted kappa, and MAE mean absolute error.}
    \label{tab:fazekas_results}
    \setlength{\tabcolsep}{4pt}
    \renewcommand{\arraystretch}{1.1}
    \resizebox{\textwidth}{!}{%
    \begin{tabular}{clcccccc}
        \toprule
        \textbf{Size} & \textbf{Strategy} & \textbf{CE $\downarrow$} & \textbf{Accuracy $\uparrow$} & \textbf{BA $\uparrow$} & \textbf{Macro-F1 $\uparrow$} & \textbf{QWK $\uparrow$} & \textbf{MAE $\downarrow$} \\
        \midrule
        15 & Age & $1.1013 \pm 0.0064$ & $0.2960 \pm 0.1081$ & $0.3200 \pm 0.0931$ & $0.2128 \pm 0.0666$ & $0.0377 \pm 0.1871$ & $0.9120 \pm 0.2918$ \\
         & Inpainting & $1.1143 \pm 0.0291$ & $0.3040 \pm 0.0219$ & $0.3600 \pm 0.0723$ & $0.2710 \pm 0.0230$ & $0.0974 \pm 0.1288$ & $0.9040 \pm 0.0456$ \\
         & Multitask & $\mathbf{1.0709 \pm 0.0142}$ & $\mathbf{0.4480 \pm 0.0996}$ & $\mathbf{0.5200 \pm 0.0960}$ & $\mathbf{0.4317 \pm 0.1060}$ & $\mathbf{0.3713 \pm 0.1196}$ & $\mathbf{0.6640 \pm 0.1252}$ \\
         & Scratch & $1.1058 \pm 0.0183$ & $0.3520 \pm 0.0522$ & $0.3867 \pm 0.0989$ & $0.3092 \pm 0.0759$ & $0.1221 \pm 0.1828$ & $0.8800 \pm 0.0980$ \\
        \midrule
        30 & Age & $1.0993 \pm 0.0032$ & $0.3760 \pm 0.0921$ & $0.4000 \pm 0.0527$ & $0.2901 \pm 0.1076$ & $0.1072 \pm 0.1456$ & $0.8160 \pm 0.2071$ \\
         & Inpainting & $1.0773 \pm 0.0426$ & $0.4160 \pm 0.0456$ & $0.4600 \pm 0.0925$ & $0.3544 \pm 0.0645$ & $0.3050 \pm 0.1917$ & $0.7120 \pm 0.1110$ \\
         & Multitask & $\mathbf{0.9541 \pm 0.0225}$ & $\mathbf{0.5280 \pm 0.0179}$ & $\mathbf{0.5400 \pm 0.0149}$ & $\mathbf{0.5241 \pm 0.0169}$ & $\mathbf{0.5077 \pm 0.0196}$ & $\mathbf{0.5120 \pm 0.0179}$ \\
         & Scratch & $1.0857 \pm 0.0122$ & $0.3680 \pm 0.1035$ & $0.3800 \pm 0.0767$ & $0.3417 \pm 0.1170$ & $0.0907 \pm 0.1091$ & $0.8240 \pm 0.1640$ \\
        \midrule
        45 & Age & $1.0992 \pm 0.0080$ & $0.3360 \pm 0.0876$ & $0.3867 \pm 0.0447$ & $0.2599 \pm 0.0860$ & $0.1131 \pm 0.0773$ & $0.9120 \pm 0.2008$ \\
         & Inpainting & $1.0645 \pm 0.0456$ & $0.3840 \pm 0.1004$ & $0.4333 \pm 0.0782$ & $0.3554 \pm 0.1280$ & $0.2380 \pm 0.1880$ & $0.7920 \pm 0.2198$ \\
         & Multitask & $\mathbf{1.0438 \pm 0.0864}$ & $\mathbf{0.5120 \pm 0.0179}$ & $\mathbf{0.5000 \pm 0.0236}$ & $\mathbf{0.4780 \pm 0.0245}$ & $\mathbf{0.4768 \pm 0.0536}$ & $\mathbf{0.5360 \pm 0.0358}$ \\
         & Scratch & $1.0636 \pm 0.0443$ & $0.3920 \pm 0.0522$ & $0.4133 \pm 0.0931$ & $0.3219 \pm 0.1067$ & $0.1672 \pm 0.1494$ & $0.7440 \pm 0.1081$ \\
        \midrule
        57 & Age & $1.0994 \pm 0.0131$ & $0.4080 \pm 0.0955$ & $0.4000 \pm 0.0707$ & $0.3052 \pm 0.0910$ & $0.1344 \pm 0.1426$ & $0.7120 \pm 0.2161$ \\
         & Inpainting & $1.0726 \pm 0.0671$ & $0.4080 \pm 0.0657$ & $0.4800 \pm 0.0650$ & $0.3563 \pm 0.0905$ & $0.2858 \pm 0.1340$ & $0.7840 \pm 0.1315$ \\
         & Multitask & $1.1961 \pm 0.1970$ & $\mathbf{0.5040 \pm 0.0669}$ & $\mathbf{0.4867 \pm 0.0558}$ & $\mathbf{0.4697 \pm 0.0594}$ & $\mathbf{0.4083 \pm 0.0663}$ & $\mathbf{0.5680 \pm 0.0716}$ \\
         & Scratch & $\mathbf{1.0354 \pm 0.0414}$ & $0.4320 \pm 0.1213$ & $0.4267 \pm 0.1234$ & $0.4139 \pm 0.1382$ & $0.2592 \pm 0.1653$ & $0.7040 \pm 0.1734$ \\
        \midrule
        75 & Age & $1.0141 \pm 0.0360$ & $0.4800 \pm 0.0748$ & $0.4133 \pm 0.0606$ & $0.3765 \pm 0.0707$ & $0.2448 \pm 0.1559$ & $0.5840 \pm 0.1688$ \\
         & Inpainting & $0.9148 \pm 0.0256$ & $\mathbf{0.5840 \pm 0.0669}$ & $\mathbf{0.5733 \pm 0.0596}$ & $\mathbf{0.5640 \pm 0.0657}$ & $\mathbf{0.5996 \pm 0.0827}$ & $\mathbf{0.4320 \pm 0.0867}$ \\
         & Multitask & $\mathbf{0.8999 \pm 0.0517}$ & $0.5360 \pm 0.0358$ & $0.5533 \pm 0.0506$ & $0.5104 \pm 0.0497$ & $0.5443 \pm 0.0378$ & $0.5040 \pm 0.0358$ \\
         & Scratch & $0.9987 \pm 0.0364$ & $0.5040 \pm 0.1252$ & $0.4333 \pm 0.0745$ & $0.3768 \pm 0.0858$ & $0.2944 \pm 0.2093$ & $0.5680 \pm 0.2644$ \\
        \midrule
        100 & Age & $1.0339 \pm 0.0200$ & $0.4400 \pm 0.0283$ & $0.3667 \pm 0.0236$ & $0.3267 \pm 0.0211$ & $0.1648 \pm 0.0895$ & $0.6160 \pm 0.0456$ \\
         & Inpainting & $\mathbf{0.8842 \pm 0.0193}$ & $\mathbf{0.6400 \pm 0.0490}$ & $\mathbf{0.5933 \pm 0.0760}$ & $\mathbf{0.5998 \pm 0.1039}$ & $\mathbf{0.6056 \pm 0.0959}$ & $\mathbf{0.3600 \pm 0.0490}$ \\
         & Multitask & $0.9243 \pm 0.0763$ & $0.5040 \pm 0.0537$ & $0.4933 \pm 0.0596$ & $0.4900 \pm 0.0510$ & $0.4735 \pm 0.0755$ & $0.5280 \pm 0.0522$ \\
         & Scratch & $0.9679 \pm 0.0315$ & $0.5040 \pm 0.0669$ & $0.4200 \pm 0.0558$ & $0.3832 \pm 0.0378$ & $0.3467 \pm 0.1662$ & $0.5280 \pm 0.1339$ \\
        \midrule
        125 & Age & $0.9860 \pm 0.0167$ & $0.5520 \pm 0.0179$ & $0.4600 \pm 0.0149$ & $0.4095 \pm 0.0128$ & $0.4019 \pm 0.0150$ & $0.4480 \pm 0.0179$ \\
         & Inpainting & $0.9517 \pm 0.0577$ & $\mathbf{0.5760 \pm 0.0607}$ & $0.5000 \pm 0.0527$ & $0.4772 \pm 0.0654$ & $0.4645 \pm 0.0859$ & $\mathbf{0.4240 \pm 0.0607}$ \\
         & Multitask & $0.9435 \pm 0.1212$ & $\mathbf{0.5760 \pm 0.0219}$ & $\mathbf{0.5467 \pm 0.0183}$ & $\mathbf{0.5536 \pm 0.0217}$ & $\mathbf{0.5075 \pm 0.0580}$ & $0.4560 \pm 0.0358$ \\
         & Scratch & $\mathbf{0.8966 \pm 0.0730}$ & $0.5600 \pm 0.0283$ & $0.4667 \pm 0.0236$ & $0.4205 \pm 0.0215$ & $0.4238 \pm 0.0395$ & $0.4480 \pm 0.0335$ \\
        \midrule
        150 & Age & $1.0040 \pm 0.0248$ & $0.5520 \pm 0.0179$ & $0.4600 \pm 0.0149$ & $0.4046 \pm 0.0237$ & $0.3840 \pm 0.0550$ & $0.4480 \pm 0.0179$ \\
         & Inpainting & $0.9397 \pm 0.0444$ & $\mathbf{0.6080 \pm 0.0335}$ & $0.5133 \pm 0.0380$ & $0.4741 \pm 0.0579$ & $\mathbf{0.5071 \pm 0.0578}$ & $\mathbf{0.3920 \pm 0.0335}$ \\
         & Multitask & $\mathbf{0.8718 \pm 0.0611}$ & $0.5680 \pm 0.0522$ & $\mathbf{0.5267 \pm 0.0365}$ & $\mathbf{0.5270 \pm 0.0353}$ & $0.4854 \pm 0.0453$ & $0.4560 \pm 0.0607$ \\
         & Scratch & $0.9104 \pm 0.0963$ & $0.5760 \pm 0.0780$ & $0.5133 \pm 0.1070$ & $0.4935 \pm 0.1410$ & $0.4637 \pm 0.1685$ & $0.4320 \pm 0.0867$ \\
        \midrule
        182 & Age & $1.0365 \pm 0.0126$ & $0.5440 \pm 0.0358$ & $0.4533 \pm 0.0298$ & $0.3948 \pm 0.0457$ & $0.3664 \pm 0.0944$ & $0.4560 \pm 0.0358$ \\
         & Inpainting & $0.9916 \pm 0.0462$ & $\mathbf{0.5920 \pm 0.0179}$ & $0.4933 \pm 0.0149$ & $0.4441 \pm 0.0135$ & $\mathbf{0.4908 \pm 0.0174}$ & $\mathbf{0.4080 \pm 0.0179}$ \\
         & Multitask & $\mathbf{0.8665 \pm 0.0568}$ & $0.5680 \pm 0.0438$ & $\mathbf{0.5267 \pm 0.0723}$ & $\mathbf{0.5168 \pm 0.0777}$ & $0.4904 \pm 0.0586$ & $0.4640 \pm 0.0456$ \\
         & Scratch & $0.9268 \pm 0.2153$ & $0.5520 \pm 0.0955$ & $0.5067 \pm 0.1188$ & $0.4922 \pm 0.1452$ & $0.4635 \pm 0.1409$ & $0.4480 \pm 0.0955$ \\
        \bottomrule
    \end{tabular}%
    }
\end{table}
\section{Results}

\subsection{Pretext Task Performance}
The single-task voxel-level brain age prediction model achieved a test MAE of $4.48 \pm 2.76$ years, compared with $5.08 \pm 3.60$ years for the multitask model. Conversely, multitask pretraining achieved slightly better inpainting performance, with a perceptual loss of 0.0042 and a PSNR of 45.00 dB, compared with 0.0044 and 44.96 dB for single-task inpainting, respectively. These results demonstrate that the two pretext tasks can be jointly optimized while maintaining comparable individual task performance. The subsequent experiments investigate whether combining these learning objectives improves the transferability of the learned representations to downstream Fazekas score prediction.

\begin{figure*}[t]
    \centering
    \includegraphics[width=\textwidth]{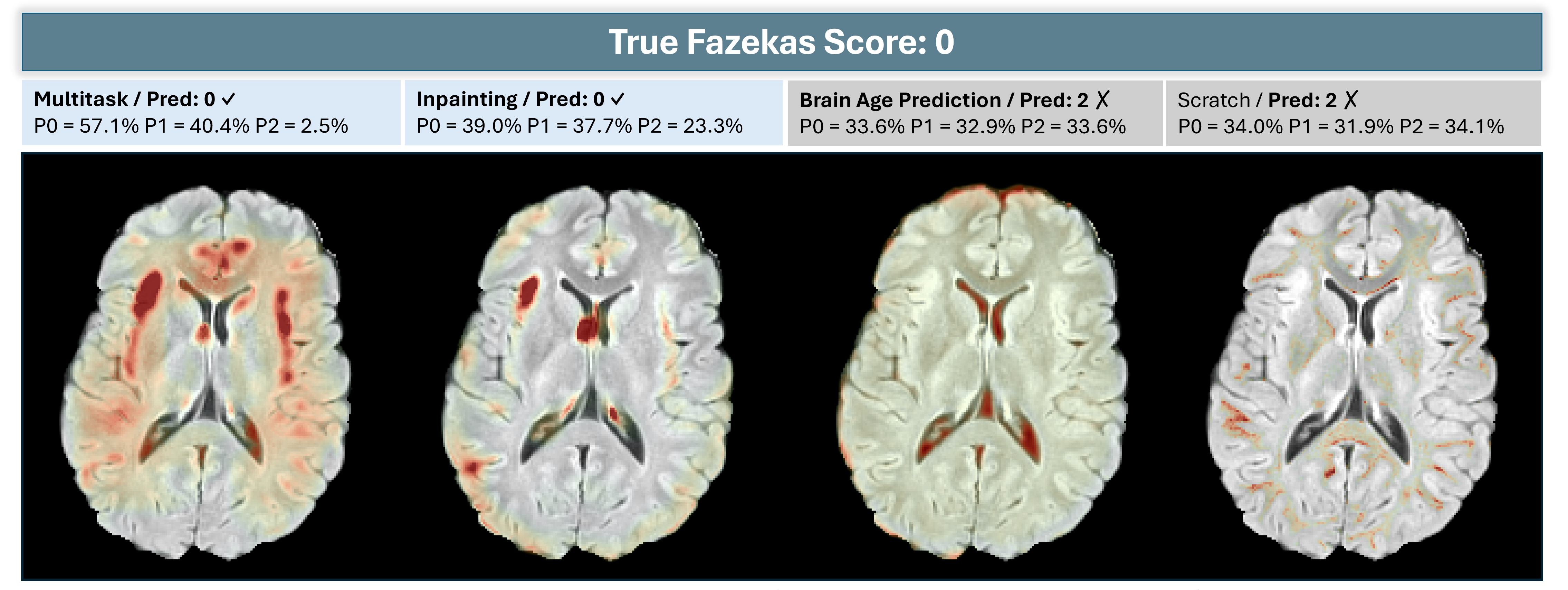}
    \caption{
    \textbf{Qualitative comparison of pretraining strategies for Fazekas score prediction using 30 labeled training images.}
    Saliency heatmaps is shown for an axial MRI slice with a true Fazekas score of 0. Multitask and inpainting pretraining yield correct predictions, whereas age pretraining and training from scratch predict Fazekas 2.}
    \label{fig:fazekas_saliency_comparison}
\end{figure*}

\subsection{Downstream Fazekas score prediction Performance}

As shown in Table~\ref{tab:fazekas_results}, multitask pretraining consistently outperformed training from scratch in balanced accuracy, macro-F1, and QWK across all nine training-set sizes, with greater improvements in low-data regimes. Multitask pretraining achieved the highest balanced accuracy and macro-F1 in seven of the nine configurations, while single-task inpainting performed better at intermediate training-set sizes of 75 and 100 subjects. Voxel-level brain age prediction alone generally underperformed training from scratch. The results obtained when including Encoder 10 in the multi-scale feature aggregation are reported in Table~\ref{tab:with_encoder10}, showing generally lower classification performance and less consistent convergence, further supporting the selection of Encoders 1–4 for the representation transfer experiments.

Figure~\ref{fig:fazekas_saliency_comparison} provides a qualitative comparison of the four training strategies using 30 labeled images. Multitask and inpainting pretraining correctly classified the illustrated subject, whereas age pretraining and training from scratch misclassified it as Fazekas 2. The multitask model assigned the highest probability to the correct class (57.1\%), highlighting differences in model predictions.

\section{Discussion}

Despite the association between WMH severity and brain aging, voxel-level brain age prediction alone provided limited transfer benefits, suggesting that the biological relevance of a pretext task does not necessarily guarantee effective representation transfer. However, its combination with image inpainting yielded more consistent improvements, supporting the complementarity of general-purpose and domain-specific learning objectives. The qualitative comparison in Figure~\ref{fig:fazekas_saliency_comparison} further illustrates these differences, with multitask pretraining producing a correct prediction and assigning greater probability to the ground-truth class than the single-task and scratch models for the selected example. The saliency maps also suggest that PVWMH Fazekas score prediction relies not only on periventricular features but also on complementary information from other brain regions, supporting the rationale behind the custom cropping function designed to maximize brain tissue preservation. Furthermore, the architectural exploration highlights the importance of encoder feature selection when adapting segmentation-oriented networks to prediction. Given that PVWMH Fazekas grading relies on the spatial distribution, extent, and morphology of hyperintensities, the progressive reduction in spatial resolution across encoder stages may result in the loss of discriminative spatial information at the bottleneck. Aggregating features from shallower encoder stages may therefore better preserve the spatial and anatomical information relevant to Fazekas score prediction.

Nevertheless, the relatively small downstream test set and the absence of external validation remain limitations of this study. Future work should investigate the influence of pretraining dataset diversity and feature aggregation strategies across larger independent cohorts and additional downstream tasks.

Taken together with our previous findings on brain MR image segmentation \cite{nasser_combining_2026,nasser_investigating_2026}, these results suggest that combining voxel-level brain age prediction and image inpainting provides more consistently transferable representations across downstream tasks than either objective alone. This highlights the potential of integrating domain-specific and general-purpose SSL objectives for developing foundation models in medical imaging.

\section{Conclusion}

This study extends our investigation of general-purpose and domain-specific self-supervised pretraining beyond segmentation to image-level prediction. The findings highlight the importance of both pretext task design and architectural adaptation in effective representation transfer. Combining voxel-level brain age prediction and image inpainting within a multitask framework provides more consistent improvements in downstream prediction performance than either objective alone, particularly when labeled data are limited, highlighting the potential of multitask pretraining to reduce reliance on annotated data for medical image prediction.

\clearpage  
\midlacknowledgments{This work was supported by research funding from the Canada Research Chairs Program. We also acknowledge the Digital Research Alliance of Canada for providing computational infrastructure support.}

\bibliography{midl-samplebibliography}

@InProceedings{Selvaraju_2017_ICCV,
author = {Selvaraju, Ramprasaath R. and Cogswell, Michael and Das, Abhishek and Vedantam, Ramakrishna and Parikh, Devi and Batra, Dhruv},
title = {Grad-CAM: Visual Explanations From Deep Networks via Gradient-Based Localization},
booktitle = {Proceedings of the IEEE International Conference on Computer Vision (ICCV)},
month = {Oct},
year = {2017}
}

@inproceedings{bousselham_legrad_2025,
	title = {{LeGrad}: {An} {Explainability} {Method} for {Vision} {Transformers} via {Feature} {Formation} {Sensitivity}},
	issn = {2380-7504},
	shorttitle = {{LeGrad}},
	url = {https://ieeexplore.ieee.org/document/11444655/},
	doi = {10.1109/ICCV51701.2025.01891},
	urldate = {2026-11-30},
	booktitle = {2025 {IEEE}/{CVF} {International} {Conference} on {Computer} {Vision} ({ICCV})},
	author = {Bousselham, Walid and Boggust, Angie and Chaybouti, Sofian and Strobelt, Hendrik and Kuehne, Hilde},
	month = oct,
	year = {2025},
	note = {ISSN: 2380-7504},
	pages = {1--10},
}

@inproceedings{schmid_quantifying_2025,
	title = {Quantifying {White} {Matter} {Hyperintensities}: {Predicting} {Periventricular} {Fazekas} {Scores} with {Uncertainty} {Estimation}},
	issn = {1945-8452},
	shorttitle = {Quantifying {White} {Matter} {Hyperintensities}},
	url = {https://ieeexplore.ieee.org/abstract/document/10981010},
	doi = {10.1109/ISBI60581.2025.10981010},
	urldate = {2026-11-24},
	booktitle = {2025 {IEEE} 22nd {International} {Symposium} on {Biomedical} {Imaging} ({ISBI})},
	author = {Schmid, Susanne and Shamaei, Amirmohammed and Souza, Roberto and Frayne, Richard},
	month = apr,
	year = {2025},
	note = {ISSN: 1945-8452},
	pages = {1--5},
}

@article{fazekas_mr_1987,
	title = {{MR} signal abnormalities at 1.5 {T} in {Alzheimer}'s dementia and normal aging},
	volume = {149},
	issn = {0361-803X},
	doi = {10.2214/ajr.149.2.351},
	language = {eng},
	number = {2},
	journal = {AJR. American journal of roentgenology},
	author = {Fazekas, F. and Chawluk, J. B. and Alavi, A. and Hurtig, H. I. and Zimmerman, R. A.},
	month = aug,
	year = {1987},
	pages = {351--356},
}

@article{spreng_neurocognitive_2022,
	title = {Neurocognitive aging data release with behavioral, structural and multi-echo functional {MRI} measures},
	volume = {9},
	copyright = {2022 The Author(s)},
	issn = {2052-4463},
	url = {https://www.nature.com/articles/s41597-022-01231-7},
	doi = {10.1038/s41597-022-01231-7},
	language = {en},
	number = {1},
	urldate = {2026-11-25},
	journal = {Scientific Data},
	publisher = {Nature Publishing Group},
	author = {Spreng, R. Nathan and Setton, Roni and Alter, Udi and Cassidy, Benjamin N. and Darboh, Bri and DuPre, Elizabeth and Kantarovich, Karin and Lockrow, Amber W. and Mwilambwe-Tshilobo, Laetitia and Luh, Wen-Ming and Kundu, Prantik and Turner, Gary R.},
	month = mar,
	year = {2022},
	pages = {119},
}

@misc{nasser_combining_2026,
	title = {Combining {General} and {Domain}-{Specific} {Pretext} {Tasks} for {Brain} {MR} {Image} {Segmentation}},
	url = {http://arxiv.org/abs/2609.30708},
	doi = {10.48550/arXiv.2609.30708},
	urldate = {2026-11-24},
	publisher = {arXiv},
	author = {Nasser, Tasneem and Schmid, Susanne and Souza, Roberto and El-Sheimy, Naser},
	month = sep,
	year = {2026},
	note = {arXiv:2609.30708 [cs.CV]},
}

@article{he_global-local_2021,
	title = {Global-local transformer for brain age estimation},
	volume = {41},
	number = {1},
	journal = {IEEE transactions on medical imaging},
	publisher = {IEEE},
	author = {He, Sheng and Grant, P Ellen and Ou, Yangming},
	year = {2021},
	pages = {213--224},
}

@article{gianchandani_reframing_2023,
	title = {Reframing the {Brain} {Age} {Prediction} {Problem} to a {More} {Interpretable} and {Quantitative} {Approach}},
	journal = {arXiv preprint arXiv:2308.12416},
	author = {Gianchandani, Neha and Dibaji, Mahsa and Bento, Mariana and MacDonald, Ethan and Souza, Roberto},
	year = {2023},
}

@inproceedings{bintsi_voxel-level_2021,
	title = {Voxel-level importance maps for interpretable brain age estimation},
	booktitle = {Interpretability of {Machine} {Intelligence} in {Medical} {Image} {Computing}, and {Topological} {Data} {Analysis} and {Its} {Applications} for {Medical} {Data}: 4th {International} {Workshop}, {iMIMIC} 2021, and 1st {International} {Workshop}, {TDA4MedicalData} 2021, {Held} in {Conjunction} with {MICCAI} 2021, {Strasbourg}, {France}, {September} 27, 2021, {Proceedings} 4},
	publisher = {Springer},
	author = {Bintsi, Kyriaki-Margarita and Baltatzis, Vasileios and Hammers, Alexander and Rueckert, Daniel},
	year = {2021},
	pages = {65--74},
}

@article{popescu_local_2021,
	title = {Local brain-age: a {U}-net model},
	volume = {13},
	journal = {Frontiers in Aging Neuroscience},
	publisher = {Frontiers Media SA},
	author = {Popescu, Sebastian G and Glocker, Ben and Sharp, David J and Cole, James H},
	year = {2021},
	pages = {761954},
}

@inproceedings{gianchandani_multitask_2024,
	address = {Cham},
	title = {A {Multitask} {Deep} {Learning} {Model} for {Voxel}-{Level} {Brain} {Age} {Estimation}},
	isbn = {978-3-031-45676-3},
	doi = {10.1007/978-3-031-45676-3_29},
	language = {en},
	booktitle = {Machine {Learning} in {Medical} {Imaging}},
	publisher = {Springer Nature Switzerland},
	author = {Gianchandani, Neha and Ospel, Johanna and MacDonald, Ethan and Souza, Roberto},
	editor = {Cao, Xiaohuan and Xu, Xuanang and Rekik, Islem and Cui, Zhiming and Ouyang, Xi},
	year = {2024},
	pages = {283--292},
}

@article{reuter_highly_2010,
	title = {Highly accurate inverse consistent registration: {A} robust approach},
	volume = {53},
	issn = {1053-8119},
	shorttitle = {Highly accurate inverse consistent registration},
	url = {https://www.sciencedirect.com/science/article/pii/S1053811910009717},
	doi = {10.1016/j.neuroimage.2010.07.020},
	number = {4},
	urldate = {2026-09-05},
	journal = {NeuroImage},
	author = {Reuter, Martin and Rosas, H. Diana and Fischl, Bruce},
	month = dec,
	year = {2010},
	pages = {1181--1196},
}

@article{he_deep_2022,
	title = {Deep {Relation} {Learning} for {Regression} and {Its} {Application} to {Brain} {Age} {Estimation}},
	volume = {41},
	copyright = {https://ieeexplore.ieee.org/Xplorehelp/downloads/license-information/IEEE.html},
	issn = {0278-0062, 1558-254X},
	url = {https://ieeexplore.ieee.org/document/9740203/},
	doi = {10.1109/TMI.2022.3161739},
	language = {en},
	number = {9},
	urldate = {2024-07-18},
	journal = {IEEE Transactions on Medical Imaging},
	author = {He, Sheng and Feng, Yanfang and Grant, P. Ellen and Ou, Yangming},
	month = sep,
	year = {2022},
	pages = {2304--2317},
}

@misc{puglisi_synthba_2024,
	title = {{SynthBA}: {Reliable} {Brain} {Age} {Estimation} {Across} {Multiple} {MRI} {Sequences} and {Resolutions}},
	shorttitle = {{SynthBA}},
	url = {http://arxiv.org/abs/2406.00365},
	language = {en},
	urldate = {2024-07-19},
	publisher = {arXiv},
	author = {Puglisi, Lemuel and Rondinella, Alessia and De Meo, Linda and Guarnera, Francesco and Battiato, Sebastiano and Ravì, Daniele},
	month = jun,
	year = {2024},
	note = {arXiv:2406.00365 [cs, eess]},
}

@article{mccreary_calgary_2020,
	chapter = {Neurology},
	title = {Calgary {Normative} {Study}: design of a prospective longitudinal study to characterise potential quantitative {MR} biomarkers of neurodegeneration over the adult lifespan},
	volume = {10},
	copyright = {© Author(s) (or their employer(s)) 2020. Re-use permitted under CC BY-NC. No commercial re-use. See rights and permissions. Published by BMJ.. http://creativecommons.org/licenses/by-nc/4.0/This is an open access article distributed in accordance with the Creative Commons Attribution Non Commercial (CC BY-NC 4.0) license, which permits others to distribute, remix, adapt, build upon this work non-commercially, and license their derivative works on different terms, provided the original work is properly cited, appropriate credit is given, any changes made indicated, and the use is non-commercial. See: http://creativecommons.org/licenses/by-nc/4.0/.},
	issn = {2044-6055, 2044-6055},
	shorttitle = {Calgary {Normative} {Study}},
	url = {https://bmjopen.bmj.com/content/10/8/e038120},
	doi = {10.1136/bmjopen-2020-038120},
	language = {en},
	number = {8},
	urldate = {2024-12-12},
	journal = {BMJ Open},
	publisher = {British Medical Journal Publishing Group},
	author = {McCreary, Cheryl R. and Salluzzi, Marina and Andersen, Linda B. and Gobbi, David and Lauzon, Louis and Saad, Feryal and Smith, Eric E. and Frayne, Richard},
	month = aug,
	year = {2020},
	pages = {e038120},
}

@article{elharrouss_image_2020,
	title = {Image {Inpainting}: {A} {Review}},
	volume = {51},
	issn = {1573-773X},
	shorttitle = {Image {Inpainting}},
	url = {https://doi.org/10.1007/s11063-019-10163-0},
	doi = {10.1007/s11063-019-10163-0},
	language = {en},
	number = {2},
	urldate = {2024-12-12},
	journal = {Neural Processing Letters},
	author = {Elharrouss, Omar and Almaadeed, Noor and Al-Maadeed, Somaya and Akbari, Younes},
	month = apr,
	year = {2020},
	pages = {2007--2028},
}

@inproceedings{tang_self-supervised_2022,
	address = {New Orleans, LA, USA},
	title = {Self-{Supervised} {Pre}-{Training} of {Swin} {Transformers} for {3D} {Medical} {Image} {Analysis}},
	copyright = {https://doi.org/10.15223/policy-029},
	isbn = {978-1-6654-6946-3},
	url = {https://ieeexplore.ieee.org/document/9879123/},
	doi = {10.1109/CVPR52688.2022.02007},
	language = {en},
	urldate = {2025-01-05},
	booktitle = {2022 {IEEE}/{CVF} {Conference} on {Computer} {Vision} and {Pattern} {Recognition} ({CVPR})},
	publisher = {IEEE},
	author = {Tang, Yucheng and Yang, Dong and Li, Wenqi and Roth, Holger R. and Landman, Bennett and Xu, Daguang and Nath, Vishwesh and Hatamizadeh, Ali},
	month = jun,
	year = {2022},
	pages = {20698--20708},
}

@misc{zheng_self-supervised_2024,
	title = {Self-{Supervised} {Pretext} {Tasks} for {Alzheimer}'s {Disease} {Classification} using {3D} {Convolutional} {Neural} {Networks} on {Large}-{Scale} {Synthetic} {Neuroimaging} {Dataset}},
	url = {http://arxiv.org/abs/2406.14210},
	doi = {10.48550/arXiv.2406.14210},
	urldate = {2025-03-13},
	publisher = {arXiv},
	author = {Zheng, Chen},
	month = jun,
	year = {2024},
	note = {arXiv:2406.14210 [eess]},
}

@incollection{cho_domain_2025,
	address = {Singapore},
	title = {Domain {Aware} {Multi}-task {Pretraining} of {3D} {Swin} {Transformer} for {T1}-{Weighted} {Brain} {MRI}},
	volume = {15473},
	isbn = {978-981-96-0900-0 978-981-96-0901-7},
	url = {https://link.springer.com/10.1007/978-981-96-0901-7_8},
	doi = {10.1007/978-981-96-0901-7_8},
	language = {en},
	urldate = {2025-03-13},
	booktitle = {Computer {Vision} – {ACCV} 2024},
	publisher = {Springer Nature Singapore},
	author = {Kim, Jonghun and Kim, Mansu and Park, Hyunjin},
	editor = {Cho, Minsu and Laptev, Ivan and Tran, Du and Yao, Angela and Zha, Hongbin},
	year = {2025},
	note = {Series Title: Lecture Notes in Computer Science},
	pages = {121--141},
}

@article{dominic_improving_2023,
	title = {Improving {Data}-{Efficiency} and {Robustness} of {Medical} {Imaging} {Segmentation} {Using} {Inpainting}-{Based} {Self}-{Supervised} {Learning}},
	volume = {10},
	issn = {2306-5354},
    url = {https://doi.org/10.3390/bioengineering10020207},
	language = {eng},
	number = {2},
	journal = {Bioengineering (Basel, Switzerland)},
	author = {Dominic, Jeffrey and Bhaskhar, Nandita and Desai, Arjun D. and Schmidt, Andrew and Rubin, Elka and Gunel, Beliz and Gold, Garry E. and Hargreaves, Brian A. and Lenchik, Leon and Boutin, Robert and Chaudhari, Akshay S.},
	month = feb,
	year = {2023},
	pages = {207},
}

@inproceedings{zhang_unreasonable_2018,
	title = {The unreasonable effectiveness of deep features as a perceptual metric},
	url = {http://openaccess.thecvf.com/content_cvpr_2018/html/Zhang_The_Unreasonable_Effectiveness_CVPR_2018_paper.html},
	urldate = {2025-03-24},
	booktitle = {Proceedings of the {IEEE} conference on computer vision and pattern recognition},
	author = {Zhang, Richard and Isola, Phillip and Efros, Alexei A. and Shechtman, Eli and Wang, Oliver},
	year = {2018},
	pages = {586--595},
}

@article{he_foundation_2025,
	title = {Foundation {Model} for {Advancing} {Healthcare}: {Challenges}, {Opportunities} and {Future} {Directions}},
	volume = {18},
	issn = {1941-1189},
	shorttitle = {Foundation {Model} for {Advancing} {Healthcare}},
	url = {https://ieeexplore.ieee.org/document/10750441/},
	doi = {10.1109/RBME.2024.3496744},
	urldate = {2025-04-30},
	journal = {IEEE Reviews in Biomedical Engineering},
	author = {He, Yuting and Huang, Fuxiang and Jiang, Xinrui and Nie, Yuxiang and Wang, Minghao and Wang, Jiguang and Chen, Hao},
	year = {2025},
	pages = {172--191},
}

@inproceedings{pathak_context_2016,
	address = {Las Vegas, NV, USA},
	title = {Context {Encoders}: {Feature} {Learning} by {Inpainting}},
	isbn = {978-1-4673-8851-1},
	shorttitle = {Context {Encoders}},
	url = {http://ieeexplore.ieee.org/document/7780647/},
	doi = {10.1109/CVPR.2016.278},
	language = {en},
	urldate = {2025-05-03},
	booktitle = {2016 {IEEE} {Conference} on {Computer} {Vision} and {Pattern} {Recognition} ({CVPR})},
	publisher = {IEEE},
	author = {Pathak, Deepak and Krahenbuhl, Philipp and Donahue, Jeff and Darrell, Trevor and Efros, Alexei A.},
	month = jun,
	year = {2016},
	pages = {2536--2544},
}

@inproceedings{nasser_investigating_2026,
	address = {Cham},
	title = {Investigating {Voxel}-{Level} {Brain} {Age} {Prediction} as a {Pretext} {Task} for {Brain} {MRI} {Segmentation}},
	isbn = {978-3-032-05325-1},
	doi = {10.1007/978-3-032-05325-1_28},
	language = {en},
	booktitle = {Medical {Image} {Computing} and {Computer} {Assisted} {Intervention} – {MICCAI} 2025},
	publisher = {Springer Nature Switzerland},
	author = {Nasser, Tasneem and Souza, Roberto and El-Sheimy, Naser},
	editor = {Gee, James C. and Alexander, Daniel C. and Hong, Jaesung and Iglesias, Juan Eugenio and Sudre, Carole H. and Venkataraman, Archana and Golland, Polina and Kim, Jong Hyo and Park, Jinah},
	year = {2026},
	pages = {289--299},
}

@misc{monai_sliding_window,
    author = {{MONAI Consortium}},
    title = {{MONAI} Sliding Window Inferer, Version 0.9.0},
    url = {https://monai.readthedocs.io/en/0.9.0/inferers.html?highlight=slidingwindowinferer#monai.inferers.SlidingWindowInferer},
}
\appendix
\begin{table}[htbp]
\centering
\caption{PVWMH Fazekas score prediction performance with encoder 10 included. Results are reported as mean $\pm$ standard deviation across available runs; single-run results are reported without standard deviation. Runs denotes the number of available runs per configuration. Dashes indicate unavailable results. Best reported values for each training size are in bold. CE denotes cross-entropy, BA balanced accuracy, QWK quadratic weighted kappa, and MAE mean absolute error.}
\label{tab:with_encoder10}
\resizebox{\textwidth}{!}{%
\begin{tabular}{clccccccc}
\toprule
\textbf{Size} & \textbf{Strategy} & \textbf{Runs} & \textbf{CE $\downarrow$} & \textbf{Accuracy $\uparrow$} & \textbf{BA $\uparrow$} & \textbf{Macro-F1 $\uparrow$} & \textbf{QWK $\uparrow$} & \textbf{MAE $\downarrow$} \\
\midrule
15 & Age & 0 & -- & -- & -- & -- & -- & -- \\
 & Inpainting & 1 & \textbf{1.0981} & 0.4000 & 0.3333 & 0.1905 & 0.0000 & \textbf{0.6000} \\
 & Multitask & 5 & 1.1022 $\pm$ 0.0319 & \textbf{0.4080 $\boldsymbol{\pm}$ 0.0769} & \textbf{0.4133 $\boldsymbol{\pm}$ 0.1095} & \textbf{0.3188 $\boldsymbol{\pm}$ 0.1419} & \textbf{0.1413 $\boldsymbol{\pm}$ 0.1880} & 0.6960 $\pm$ 0.1284 \\
 & Scratch & 1 & 1.2000 & 0.4000 & 0.3333 & 0.1905 & 0.0000 & \textbf{0.6000} \\
\midrule
30 & Age & 0 & -- & -- & -- & -- & -- & -- \\
 & Inpainting & 1 & 1.0998 & 0.4000 & 0.3333 & 0.1905 & 0.0000 & 0.6000 \\
 & Multitask & 4 & \textbf{1.0305 $\boldsymbol{\pm}$ 0.0732} & \textbf{0.5200 $\boldsymbol{\pm}$ 0.0327} & \textbf{0.5167 $\boldsymbol{\pm}$ 0.0638} & \textbf{0.4944 $\boldsymbol{\pm}$ 0.0466} & \textbf{0.4788 $\boldsymbol{\pm}$ 0.0570} & \textbf{0.5300 $\boldsymbol{\pm}$ 0.0383} \\
 & Scratch & 1 & 1.1503 & 0.2000 & 0.3333 & 0.1111 & 0.0000 & 1.2000 \\
\midrule
45 & Age & 0 & -- & -- & -- & -- & -- & -- \\
 & Inpainting & 0 & -- & -- & -- & -- & -- & -- \\
 & Multitask & 5 & 1.1108 $\pm$ 0.0255 & \textbf{0.4000 $\boldsymbol{\pm}$ 0.0490} & \textbf{0.4400 $\boldsymbol{\pm}$ 0.0863} & \textbf{0.3369 $\boldsymbol{\pm}$ 0.0796} & \textbf{0.2270 $\boldsymbol{\pm}$ 0.1586} & \textbf{0.7520 $\boldsymbol{\pm}$ 0.0716} \\
 & Scratch & 1 & \textbf{1.0940} & 0.3600 & 0.4333 & 0.3000 & 0.1905 & 0.8800 \\
\midrule
57 & Age & 0 & -- & -- & -- & -- & -- & -- \\
 & Inpainting & 1 & 1.1142 & \textbf{0.4000} & 0.3333 & 0.1905 & 0.0000 & \textbf{0.8000} \\
 & Multitask & 5 & 1.1438 $\pm$ 0.0540 & 0.3280 $\pm$ 0.1481 & \textbf{0.4200 $\boldsymbol{\pm}$ 0.1145} & \textbf{0.2708 $\boldsymbol{\pm}$ 0.1814} & \textbf{0.1601 $\boldsymbol{\pm}$ 0.2174} & 0.9360 $\pm$ 0.2823 \\
 & Scratch & 2 & \textbf{1.1137 $\boldsymbol{\pm}$ 0.0191} & 0.2800 $\pm$ 0.1131 & 0.3333 $\pm$ 0.0000 & 0.1786 $\pm$ 0.0955 & 0.0388 $\pm$ 0.0549 & 0.9400 $\pm$ 0.3677 \\
\midrule
75 & Age & 0 & -- & -- & -- & -- & -- & -- \\
 & Inpainting & 1 & 1.1410 & 0.4000 & 0.3333 & 0.1905 & 0.0000 & 0.6000 \\
 & Multitask & 5 & \textbf{1.0643 $\boldsymbol{\pm}$ 0.1679} & \textbf{0.4960 $\boldsymbol{\pm}$ 0.0921} & \textbf{0.4667 $\boldsymbol{\pm}$ 0.0972} & \textbf{0.3983 $\boldsymbol{\pm}$ 0.1404} & \textbf{0.3604 $\boldsymbol{\pm}$ 0.2099} & \textbf{0.5440 $\boldsymbol{\pm}$ 0.1043} \\
 & Scratch & 2 & 1.0680 $\pm$ 0.0027 & 0.4000 $\pm$ 0.0000 & 0.3333 $\pm$ 0.0000 & 0.2435 $\pm$ 0.0749 & 0.0270 $\pm$ 0.0382 & 0.6400 $\pm$ 0.0566 \\
\midrule
100 & Age & 4 & 1.0414 $\pm$ 0.0137 & 0.4600 $\pm$ 0.0952 & 0.3833 $\pm$ 0.0793 & 0.3369 $\pm$ 0.0719 & 0.1701 $\pm$ 0.1939 & 0.6100 $\pm$ 0.1438 \\
 & Inpainting & 3 & \textbf{0.9267 $\boldsymbol{\pm}$ 0.0115} & \textbf{0.6000 $\boldsymbol{\pm}$ 0.0693} & 0.5222 $\pm$ 0.0962 & 0.4929 $\pm$ 0.1345 & 0.4946 $\pm$ 0.1490 & \textbf{0.4000 $\boldsymbol{\pm}$ 0.0693} \\
 & Multitask & 4 & 0.9449 $\pm$ 0.1021 & 0.5400 $\pm$ 0.1200 & \textbf{0.5667 $\boldsymbol{\pm}$ 0.1414} & \textbf{0.5391 $\boldsymbol{\pm}$ 0.1182} & \textbf{0.5120 $\boldsymbol{\pm}$ 0.1518} & 0.5000 $\pm$ 0.1200 \\
 & Scratch & 2 & 0.9980 $\pm$ 0.0157 & 0.5000 $\pm$ 0.0849 & 0.4333 $\pm$ 0.0471 & 0.4077 $\pm$ 0.0106 & 0.3411 $\pm$ 0.0955 & 0.5200 $\pm$ 0.1131 \\
\midrule
125 & Age & 2 & 1.0646 $\pm$ 0.0284 & 0.5000 $\pm$ 0.1414 & 0.4167 $\pm$ 0.1179 & 0.3175 $\pm$ 0.1796 & 0.2222 $\pm$ 0.3143 & \textbf{0.5000 $\boldsymbol{\pm}$ 0.1414} \\
 & Inpainting & 1 & \textbf{0.9773} & \textbf{0.5200} & 0.4333 & 0.3711 & 0.3902 & 0.5200 \\
 & Multitask & 5 & 1.1034 $\pm$ 0.2875 & 0.5040 $\pm$ 0.0829 & \textbf{0.4800 $\boldsymbol{\pm}$ 0.0558} & \textbf{0.4697 $\boldsymbol{\pm}$ 0.0651} & \textbf{0.4708 $\boldsymbol{\pm}$ 0.1044} & 0.5200 $\pm$ 0.1020 \\
 & Scratch & 1 & 2.0402 & 0.3600 & 0.3000 & 0.2771 & 0.2400 & 0.6800 \\
\midrule
150 & Age & 5 & 1.0499 $\pm$ 0.0089 & 0.4960 $\pm$ 0.0727 & 0.4133 $\pm$ 0.0606 & 0.3634 $\pm$ 0.0526 & 0.2920 $\pm$ 0.1154 & 0.5200 $\pm$ 0.0938 \\
 & Inpainting & 1 & \textbf{0.9416} & \textbf{0.6000} & 0.5000 & 0.4507 & 0.5098 & \textbf{0.4000} \\
 & Multitask & 5 & 1.1277 $\pm$ 0.3730 & 0.5920 $\pm$ 0.0593 & \textbf{0.5733 $\boldsymbol{\pm}$ 0.0494} & \textbf{0.5723 $\boldsymbol{\pm}$ 0.0608} & \textbf{0.5221 $\boldsymbol{\pm}$ 0.0306} & 0.4480 $\pm$ 0.0593 \\
 & Scratch & 5 & 1.1567 $\pm$ 0.3835 & 0.5440 $\pm$ 0.0358 & 0.4733 $\pm$ 0.0723 & 0.4382 $\pm$ 0.0903 & 0.3502 $\pm$ 0.1745 & 0.5040 $\pm$ 0.0727 \\
\midrule
182 & Age & 4 & 1.0578 $\pm$ 0.0060 & 0.5200 $\pm$ 0.0462 & 0.4333 $\pm$ 0.0385 & 0.3642 $\pm$ 0.0589 & 0.3031 $\pm$ 0.1219 & 0.4800 $\pm$ 0.0462 \\
 & Inpainting & 5 & \textbf{1.0184 $\boldsymbol{\pm}$ 0.0283} & \textbf{0.5440 $\boldsymbol{\pm}$ 0.0456} & \textbf{0.4533 $\boldsymbol{\pm}$ 0.0380} & 0.3993 $\pm$ 0.0353 & \textbf{0.3986 $\boldsymbol{\pm}$ 0.0685} & \textbf{0.4560 $\boldsymbol{\pm}$ 0.0456} \\
 & Multitask & 5 & 1.4269 $\pm$ 0.7639 & 0.4880 $\pm$ 0.0522 & 0.4333 $\pm$ 0.0527 & \textbf{0.4206 $\boldsymbol{\pm}$ 0.0639} & 0.3520 $\pm$ 0.0692 & 0.5440 $\pm$ 0.0456 \\
 & Scratch & 5 & 1.9744 $\pm$ 0.9208 & 0.4640 $\pm$ 0.0607 & 0.4000 $\pm$ 0.0624 & 0.3622 $\pm$ 0.0954 & 0.1255 $\pm$ 0.2345 & 0.6000 $\pm$ 0.1095 \\
\bottomrule
\end{tabular}%
}
\end{table}

\end{document}